\documentclass[11pt,a4paper]{article}

\usepackage[T1]{fontenc}
\usepackage[utf8]{inputenc}
\usepackage{lmodern}
\usepackage[a4paper,margin=2.5cm]{geometry}
\usepackage{microtype}
\usepackage{graphicx}
\usepackage{booktabs}
\usepackage{array}
\usepackage{longtable}
\usepackage{enumitem}
\usepackage{xcolor}
\usepackage{amsmath}
\usepackage{booktabs}
\usepackage{multirow}
\usepackage{url}
\usepackage[numbers,sort&compress]{natbib}
\usepackage{tikz}
\usepackage{pifont}

\title{eCREAM-medCorpus-v1.1, a freely accessible dataset of 9.3 million clinical notes from emergency departments of five Italian hospitals}

\author{
Pietro Ferrazzi$^{1}$ \and
Martina Calderaro$^{4}$  \and
Pedro Gabriel Campana$^{1,3}$ \and
Felice Catania$^{4}$  \and
Lisa Fontana$^{1}$ \and
David Frontini$^{4}$  \and
Giulia Ghilardi$^{2}$ \and 
Tiziano Labruna$^{1}$ \and
Alberto Lavelli$^{1}$ \and
Giovanni Nattino$^{2}$ \and 
Fabiola Signorini$^{2}$ \and 
Manuela Speranza$^{1}$ \and
Roberto Zanoli$^{1}$ \and
Daniela Zatelli$^{2}$ \and
Guido Bertolini$^{2}$ \and
Bernardo Magnini$^{1}$ 
\\\\
$^{1}$ Fondazione Bruno Kessler, Trento, Italy\\
$^{2}$ Istituto di Ricerche Farmacologiche Mario Negri IRCCS, Milan, Italy\\
$^{3}$ University of Padua, Padua, Italy\\
$^{4}$ Astir srl, Milan, Italy
}

\date{}

\begin{document}

\maketitle

\begin{abstract}
While clinical notes serve as a backbone for several research fields, access to large-scale real-world clinical text remains limited by privacy, governance, and data-quality challenges. 
We present eCREAM-medCorpus-v1.1, a large-scale dataset of de-identified emergency
department clinical notes collected from five Italia hospitals, composed by $9.3$ million free-text clinical notes and $293.6$ million words. 
The resource is released\footnote{Data is released at \url{huggingface.co/datasets/NLP-FBK/eCREAM-medCorpus-v1.1}} under a Creative Common Attribution licence (CC-BY 4.0), and it is intended to support
clinical natural language processing, information extraction, language
model adaptation and evaluation, and research on cross-institutional
generalisation. We describe the data-generation, the de-identification
procedures and validation, and the release format.
\end{abstract}

\section{Background \& Summary } 

Clinical notes are unstructured textual records generated as part of routine healthcare delivery. They contain  rich and heterogeneous information about patients' medical history, such as diagnoses, treatments, and clinical outcomes, documented and shared by healthcare professionals~\citep{Donnelly1997TheLO}. 
They act as the foundation for tracking  medical information originating from patient and healthcare staff interactions, making note of all information considered worth reporting by the professional writing them. 
On the one hand, they serve as patients' medical records throughout time. On the other, their aggregation can lead to analyses on the general population over which they are collected. Beyond patient- or population-centered studies, clinical notes reflect and shape the reasoning processes and clinical decisions of the professionals involved in patient care~\citep{Weed1969POMR,Good1994Medicine,Anspach1988MedicalDiscourse}. 

\paragraph{Clinical Notes in Emergency Medicine.}
Emergency Departments (EDs) play a central role in healthcare systems, serving as the main point of access for acute and unplanned care. Despite their importance, emergency medicine has historically received less attention in evidence-based research than other medical specialties. This gap is partly attributable to the fragmented and heterogeneous nature of emergency care, combined with the time-critical conditions under which it is delivered. These characteristics make traditional, manually intensive approaches to data collection difficult to implement on a large scale.
The heterogeneity of information sources in EDs impacts clinical notes too, as they can be written by different actors, including emergency doctors, nurses, and specialists, introducing large degrees of stylistic and linguistic variability~\citep{10.1007/s12160-016-9792-x}. Furthermore, they combine specialized medical terminology with more informal expressions linked to time constraints, personal preferences, and other contextual reasons that guide the note writing processes~\citep{Dzuganova2019MedicalLanguage}. 

\paragraph{Clinical Notes for Research.} 
While representing a cornerstone for a number of research projects and retrospective analysis, \textbf{the availability of clinical notes for research purposes remains constrained by significant privacy concerns}, which represent the main barriers to accessing and processing these data at scale.
Availability for research remains limited by several regulatory and technical barriers. From a regulatory perspective, health data are often classified as a special category of personal data under frameworks such as the European Union General Data Protection Regulation (GDPR), and their secondary use is subject to strict requirements concerning privacy, data protection, and governance. From a technical perspective, clinical notes are written in natural language and exhibit substantial variability across clinicians, departments, and healthcare institutions, making the automatic extraction of relevant information particularly challenging across sources. Moreover, hospitals often rely on external data management providers, further increasing the complexity of data access procedures.
As a result, access to large-scale collections of real-world clinical data remains limited. This scarcity is often addressed by relying on alternative sources of medical text, such as scientific publications available through resources like PubMed\footnote{\url{https://pubmed.ncbi.nlm.nih.gov/}}. Although these sources provide substantial amounts of domain-specific knowledge, they cannot replace clinical notes. Scientific articles describe medical knowledge and research findings, whereas clinical notes capture the information documented during actual patient care. The distinction is especially important for developing and evaluating systems intended to support clinical workflows, which must operate on the types of data encountered in real healthcare settings.

\paragraph{Publicly Available Datasets of Clinical Notes.}
Despite the barriers described above, a few initiatives have shown that \textbf{releasing real clinical notes for research is difficult but feasible}. The most prominent example is the MIMIC family of databases, distributed through PhysioNet~\cite{pollard_physionet_2026} under a credentialed-access model that requires training in human-subjects research and a signed data use agreement. MIMIC-III~\citep{johnson2016mimic} made available de-identified notes of patients admitted to critical care units at the Beth Israel Deaconess Medical Center, and quickly became the reference corpus for clinical Natural Language Processing (NLP). Its successor, MIMIC-IV~\citep{johnson2023mimic}, released free-text discharge summaries and radiology reports as a dedicated module (MIMIC-IV-Note)~\citep{PhysioNet-mimic-iv-note-2.2}, and added an emergency department module (MIMIC-IV-ED)~\citep{PhysioNet-mimic-iv-ed-2.2}. Domain-specific collections such as MIMIC-CXR~\citep{johnson2019mimic}, with over 200,000 radiology reports paired with chest X-rays, follow the same model. 
Outside the English-speaking context, public resources are scarcer and often rely on alternative strategies to work around privacy restrictions, for instance by using clinical case reports from the scientific literature, as in the multilingual E3C corpus~\citep{magnini-etal-2020-e3c} or the French CAS corpus~\citep{grabar-etal-2018-cas}, by manually curating and de-identifying or pseudonymizing small corpora (i.e., hundreds to thousands of notes), as in the German GraSCCo~\citep{modersohn2022grascco} and CARDIO:DE~\citep{richter2023distributable}, the Spanish and Catalan CARMEN-I \citep{PhysioNet-carmen-i-1.0.1} or, more recently, by generating synthetic notes with large language models~\citep{kweon-etal-2024-publicly}, or even employing medical experts to manually write synthetic cases~\cite{tannier2026parhafhumanauthoredcorpusclinical}. Taken together, these efforts show that public clinical text resources can be built, but they also expose clear gaps: large-scale collections of real-settings notes are in English and come from specific US institutions, and remain unavailable beyond that.


\paragraph{The eCREAM-medCorpus-v1.1.}
In this paper, we introduce \textit{\textbf{eCREAM-medCorpus-v1.1}}. To the best of our knowledge, the corpus is the \textbf{largest publicly available collection of real-world clinical notes in a language other than English}, exceeding existing resources by several orders of magnitude. The version we describe in this paper contains approximately \textbf{9.3 million notes and 294 million words}, compared with at most a few thousand in previously released corpora such as the ones described above. The current version comprises all clinical notes written in the Emergency Departments of five Italia hospitals over a three-year span (2021-2023). As described in Section ~\ref{sec:methods}, future versions of the dataset are expected to be enriched and expanded by additional notes from both Italian and European institutions.

\section{Methods} \label{sec:methods}

\paragraph{The eCREAM Project.}
The creation and curation of the \textit{\textbf{eCREAM-medCorpus}} have been carried out in the context of eCREAM (enabling Clinical Research in Emergency and Acute care Medicine), a five-year project funded by the Horizon Europe program (grant agreement no. 101057726). The project is coordinated by the Mario Negri Institute for Pharmacological Research and brings together 11 partners from eight European countries: France, Greece, England, Italy, Poland, Slovakia, Slovenia, and Switzerland. 
The primary objective of the project is to extract high-quality, research-ready data directly from the Electronic Health Records (EHRs) used in Emergency Departments. 

An important objective of eCREAM is to make the resulting data suitable for long-term sharing and reuse by applying the FAIR principles: Findability, Accessibility, Interoperability, and Reusability \cite{wilkinson2016fair}. These efforts are undertaken in accordance with European data protection requirements. Within this framework, eCREAM is developing a large-scale, multicentre collection of clinical notes from Emergency Departments across Europe, encompassing five languages and complemented by domain-expert-annotated subsets. The current version of the dataset comprises data gathered from the first \textbf{five} Italia hospitals involved in the project (the Rivoli Hospital, the San Giovanni Bosco Hospital in Turin, the Sant'Andrea Hospital in Vercelli, the San Luigi Gonzaga Hospital in Orbassano, and the Alessandria Hospital). 
Further data from the other participating hospitals are expected to be incorporated as the project progresses, resulting in updated versions of the dataset.

\paragraph{Ethics Protocol, Submission, and Approval Process.}
The collection of clinical notes included in the \textbf{\textit{eCREAM-medCorpus}} has been carried out according to the \textit{NLP-DeVal} study protocol~\cite{Bertolini2024NLPDeVal} (Development and Validation of a Natural Language Processing Tool to Enable Clinical Research in Emergency and Acute Care Medicine; ClinicalTrials.gov: NCT06240572), a retrospective, observational, multicentre study and the first pillar of the eCREAM project. The study aims to exploit and validate a large language model in extracting clinically relevant information from free-text emergency department notes. To this end, each participating hospital was asked to provide a large set of free-text clinical notes extracted from their EHR systems, covering patients who visited the ED between 2021 and 2023.
The NLP-DeVal study protocol has been submitted to the Ethics Committees (ECs) of $30$ participating centers across $6$ countries: $16$ in Italy, $4$ in the UK, $3$ in Poland, $1$ in Slovenia, $5$ in Greece, and $1$ in Switzerland. 
The study protocol was approved by the ECs of most participating centers. At the time of writing, $21$ centers remain involved in the project, while $8$ centers ($4$ in Italy, $1$ in Poland, and $3$ in the United Kingdom) discontinued their participation for organizational reasons, and authorization was not granted by one Swiss EC, which raised concerns about the privacy implications of transnational data transfers.

The ethics approval process took substantially longer than initially expected, with several ECs requiring more than twelve months from submission to reach a decision.  This delay appears to reflect a broader unpreparedness of ethics committees to evaluate studies of this nature (specifically, retrospective studies involving de-identified free-text EHR data and NLP-based processing) rather than substantive ethical objections. The novel combination of retrospective design, large-scale text data, and cross-institutional data sharing appeared to fall outside the scope of established assessment procedures in several institutions, resulting in uncertainty over how the proposed research should be evaluated and, consequently, in extended review processes. Thus, the delays seem to have arisen primarily from procedural and regulatory uncertainty surrounding this type of study, rather than from explicit objections to its underlying ethical principles.

In addition to obtaining ethical approval, establishing data transfer agreements between the coordinator and each participating hospital represented another technical and administrative challenge. The agreements often required several rounds of review by institutional legal and data protection offices, which sought additional information on the proposed privacy safeguards, data flows, and the respective responsibilities of the parties under the GDPR before authorizing their signature.

Taken together, these observations highlight a structural gap in the current regulatory landscape: while GDPR provides a robust framework for data protection, the practical implementation of ethics review for NLP-based, retrospective studies remains insufficiently standardized across European institutions, representing a significant bottleneck for this type of research. We believe that the effort performed in the context of this work could serve as a basis for similar initiatives in the future.

\paragraph{Removal of Identifiers.}

\begin{figure}[htbp]
    \centering
    \includegraphics[width=\textwidth]{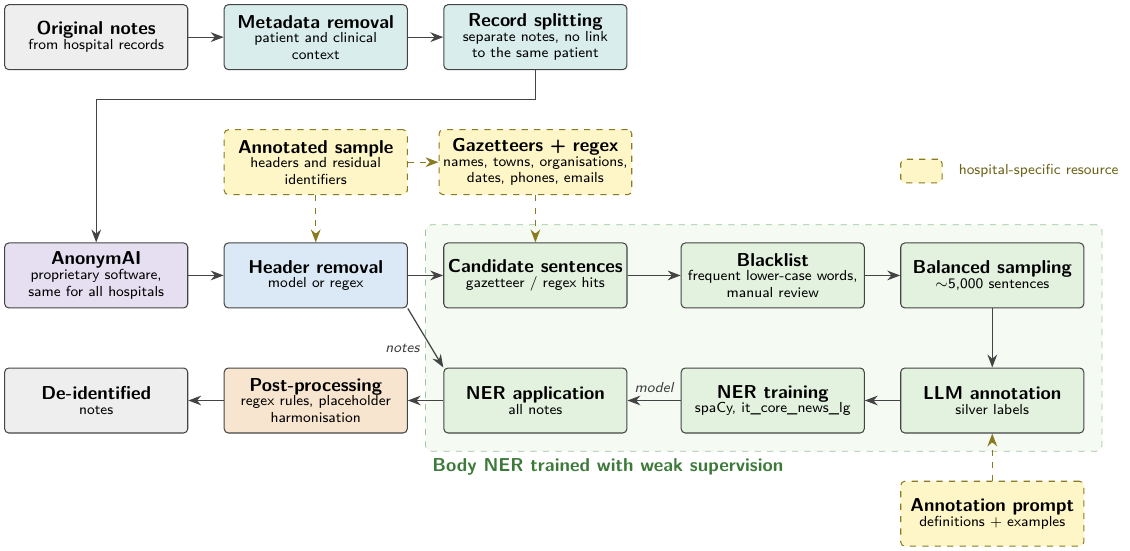}
    \caption{\textbf{De-Identification Pipeline.} Metadata are removed from the original notes and each patient's record is split into separate notes (light blue). The free text is then processed using AnonymAI (purple) and a hospital-specific pipeline (green) before post-processing. Dashed boxes are the resources built specifically for each hospital.}
    \label{fig:deidentification-pipeline}
\end{figure}

For \textbf{five} Italia hospitals, the entire process, including execution of the data transfer agreement, has been fully completed. To comply with the requirements of the approved protocol, the notes undergo a \textbf{four-stage de-identification process} (Figure~\ref{fig:deidentification-pipeline}): 
\begin{enumerate}
    \item First, all metadata referencing the patient and clinical context (names, dates, diagnoses, disposition, etc.) are removed.
    \item Second, notes documenting different aspects of the same patient's clinical record (e.g., medical history, clinical examination, and clinical course) are separated. For instance, the text about the patient's \textit{anamnesis} and \textit{clinical diary} is split into separate notes that cannot be reassembled.
    \item Third, a certified de-identification software (AnonymAI) is applied to eliminate residual references to third parties (e.g., names and contact details of relatives).
    \item Fourth, a custom de-identification pipeline is designed and specialized for each hospital.
\end{enumerate}

The resulting de-identified notes from all hospitals are then combined before public release to further reduce the risk of identifying a note to a specific hospital. We provide a description of the evaluation of the third and fourth steps in Section ~\ref{sec:technical_validation}.

Following metadata removal and patient-based records splitting into notes, the last two steps of the de-identification process focus on the removal of references to patients or third parties in the notes' free text.
The first of the two steps involves using a hospital-agnostic proprietary software approved by the Ethics Committees. The second builds on the outputs of the previous by designing a hospital-specific custom pipeline.

Overall, the de-identification of the free text targets names, dates,
locations, phone numbers, family members, emails, social numbers, and healthcare organization names. The complete taxonomy and
definitions are provided in Table~\ref{tab:indetifiers_taxonomy}.
In practice, each textual span identified as belonging to one of these classes has been replaced by a placeholder.

\begin{table}[ht]
\centering
\label{tab:indetifiers_taxonomy}
\begin{tabular}{p{0.20\textwidth}p{0.22\textwidth}p{0.50\textwidth}}
\toprule
\textbf{Placeholder} & \textbf{In the corpus} & \textbf{Description} \\
\midrule
\texttt{NAME} & \texttt{[NOME\_PERSONA]} & All names (first name and/or surname), whether they belong to patients, relatives, healthcare staff or others. \\
\texttt{PHONE\_NUMBER} & \texttt{[NUM\_TELEFONO]} & All telephone and fax numbers, including those of healthcare facilities and their staff. \\
\texttt{FAMILY\_MEMBER} & \texttt{[PARENTE]} & Common terms for interpersonal and family relationships, such as `mother', `children', `friend', `neighbour', etc. \\
\texttt{PLACE} & \texttt{[LUOGO]} & All geographical references, including names of towns, streets, localities, house numbers, postcodes and province codes. \\
\texttt{ORGANIZATION} & \texttt{[ORGANIZZAZIONE]} & Names of healthcare facilities, hospitals, care homes, retirement homes, residential care homes, etc. \\
\texttt{EMAIL} & \texttt{[EMAIL]} & All email addresses. \\
\texttt{DATE} & \texttt{[DATA]} & All dates in numerical format, such as ``17/08'', ``2023'', ``15-9-2021'', and also the names of months and days of the week, for example ``August'', ``Tuesday'', etc. \\
\texttt{SOCIAL\_NUMBER} & \texttt{[CODICE\_FISCALE]} & All codes that are unique identifiers of a person (e.g., tax codes and identity card numbers). \\
\bottomrule
\end{tabular}
\caption{\textbf{Patient and Third-Party Identifiers Removed from the Free Text of the Notes.} For each category, we report the placeholder that replaces the identifier, a short description of the category and, since the placeholders are inserted in the notes in the same language as the text, the Italian placeholder that appears in the released corpus, enclosed in square brackets.\\}
\end{table}

\paragraph{Information Loss Due to the De-Identification Process.}

The multi-stage de-identification procedure was designed to minimize the risk of patient identification and ensure compliance with the ethical requirements governing the use and dissemination of the data. Its design reflects a trade-off between privacy protection and the amount of information retained in the resulting dataset. In this respect, eCREAM-medCorpus prioritizes privacy preservation, with the aim of enabling public release of the resource under a permissive license.
This design choice explicitly entails some limitations in terms of the analyses that can be performed on the dataset. The removal of metadata prevents analyses that require information that is contextual to the clinical notes themselves.  Similarly, separating notes belonging to the same patient prevents them from being linked across different stages of an ED visit. Consequently, the resource cannot support longitudinal analyses of patients' trajectories within the ED or investigations of repeated visits by the same individual on different days. This represents a significant distinction between the eCREAM-medCorpus and existing resources, which prioritized information richness at the cost of much stricter licensing (i.e., MIMIC), or significantly smaller scales (i.e., datasets in languages other than English). Furthermore, we prioritize recall over precision in the de-identification process, meaning that we employed methods that ensure the lowest amount of missed identifiers at the cost of removing from the notes potentially useful clinical information.



\section{Data Records }

The eCREAM-medCorpus-v1.1 dataset is distributed through HuggingFace at \textit{NLP-FBK/eCREAM-medCorpus}.

The release is an HuggingFace repository that contains a \texttt{README.md} file with a description of the dataset, the \texttt{LICENSE}, a \texttt{USER\_GUIDELINES.md}, and the files required by the \texttt{datasets} library of HuggingFace to load the data.

The dataset contains three columns:
\begin{itemize}
    \item \textbf{id}: A unique pseudo-identifier assigned to each clinical note within this dataset. It is used solely to distinguish records in the released corpus and cannot be used to recover or link back to the original identifiers used by the participating hospitals.
    \item \textbf{text}: The full text of the clinical note, after the data processing and de-identification procedures described in the accompanying documentation.
    \item \textbf{type}: The type of clinical note, defined according to the stage of the patient's journey within the emergency department at which the note was written. Examples include anamnesis, triage, discharge letter, and specialist consultation.
\end{itemize}

\section{Data Overview}


\begin{table}[ht]
\centering
\label{tab:release_summary}
\begin{tabular}{lr}
\\
\toprule
Statistic & Value \\
\midrule
Hospitals & 5 \\
Clinical notes & 9{,}288{,}801 \\
Words/tokens & 293.6 million words \\
Note categories & 12 \\
De-identification placeholders & 4.18 million \\
Collection period & 2021--2023 \\
\bottomrule
\end{tabular}
\caption{\textbf{Summary} of the eCREAM-medCorpus-v1.1 release.}
\end{table}

The eCREAM-medCorpus-v1.1 contains $9{,}288{,}801$ clinical notes (293.6 million words) written in the Emergency Departments of five Italia hospitals between 2021 and 2023 (Table~\ref{tab:release_summary}).
To reduce the risk of patient identification, the names of the hospitals to which notes belong are replaced by identifiers in the following Sections.

\paragraph{Note Categories.} The notes belong to 12 categories, defined by the stage of the visit in which they were written: 
nursing notes, clinical diary, discharge letter, triage, medical visit, anamnesis, radiology report, vital parameters, laboratory report, specialist consultation, home therapy, and other test.
The most frequent categories are nursing notes (2.3 million notes, 25\% of the corpus), clinical diaries (1.3 million) and discharge letters (1.1 million). Not all categories are available for every hospital, because each EHR system organizes the documentation differently. The same category can also have a different content in different hospitals. In H1 and H3, most discharge letters contain only the diagnosis codes (median length of one word), in H1 most anamneses are short (median length of four words), and in H4 most radiology reports contain only the name of the examination (median length of six words), while in the other hospitals these types are narrative texts. The longest narrative notes are specialist consultations (median length between 64 and 124 words), and the shortest are nursing notes, vital parameters and home therapies, which typically contain a few words or a list of values. Laboratory reports, which are long tables of test results, make up 4\% of the notes but 23\% of the words of the corpus. Overall, the mean length ranges from 18.2 words per note in H3 to 50.7 in H2.

\paragraph{De-identification Placeholders.} The released notes contain 4.18 million placeholders, i.e., 14.2 every 1,000 words.
Dates are the most frequent placeholder (6.8 every 1,000 words), followed by family members, names and places (about 2 each); telephone numbers are less frequent (1.2), and organizations, email addresses and social numbers are rare. The density of placeholders varies across hospitals, from 9.6 every 1,000 words in H3 to 20.7 in H4. These differences reflect both the content of the notes (e.g., the share of short structured notes) and the de-identification itself, since part of the placeholders are false positives, i.e., words that are not identifiers but were replaced to maximize recall.
The identifiers that may still be present in clear text are analysed in Section~\ref{sec:residual_identifiers}.

\section{Technical Validation} \label{sec:technical_validation}

In the following we present an overview of the de-identification steps and the analysis of its effectiveness. First, we perform a manual assessment of the performances of the proprietary software AnonymAI (Section ~\ref{sec:validation_anonymai}). Then, we provide the evaluation of the hospital-specific custom pipeline (Section~\ref{sec:verification_hospital_specific}).

\subsection{Assessment of AnonymAI}\label{sec:validation_anonymai}



We employ AnonymAI, a certified software solution designed by Maize to detect and remove personal data entities from free text. Specifically, the software is configured to identify and remove first and last names, telephone numbers, addresses, locations, references to family relationships, and social numbers.
The proprietary software comes with a performance certification that meets the requirements of the study protocol approved by the Ethics Committees. Nevertheless, we performed a \textbf{manual evaluation to assess the performance} of this step. There are two types of errors that have different implications: False Positives (\textit{FPs}) are textual spans that are assigned to a category they do not belong to (e.g., the de-identified sentence \textit{``the patient suffers from dyspnea and PHONE''} contains a false positive); False Negatives (\textit{FNs}) are textual spans that should be replaced but have not been (e.g. \textit{``the patient can be contacted at +39 3336547382''}).
While \textit{FPs} result in a loss of medical or contextual information, \textit{FNs} represent a risk for privacy preservation. 
We quantify the performance of AnonymAI in terms of \textit{FPs} and \textit{FNs} by manually annotating a set of notes.

\paragraph{Manual Error Annotation.}
We annotated two separate datasets for FPs and FNs. The FN reference dataset comprised 1000 clinical notes (194,262 words). The FP reference dataset comprised 1004 clinical notes (140,271 words).
For both tasks, annotators marked entities of four different types: \textit{LOCATION} (geographical references, including proper names of countries, regions and cities, as well as addresses and postal codes); \textit{PERSON} (proper names referring to individuals, including patients, relatives and healthcare professionals); \textit{PERSREL} (common nouns denoting family or kinship relationships as mother, father, husband, daughter, etc.); \textit{PHONE} (telephone and fax numbers).
The annotation guidelines have been developed by a pool of two annotators through an iterative process consisting of the following phases: guideline definition, annotation of a few samples, discussion on disagreement and problematic cases, and consequent updating of the guidelines. 

Inter-annotator agreement was assessed on a sample of 500 clinical notes for the annotation of FNs and on a sample of 200 documents for FPs, using the Dice coefficient \cite{dice1945measures}. For FNs, the overall micro-averaged Dice coefficient was $88.8$, while the macro-averaged Dice coefficient was $87.8$. For FPs, the corresponding scores were $89.1$ and $85.8$, respectively. 

\paragraph{Results.}

The manual assessment resulted in three main findings: 
(i) many clinical notes contain headers (i.e., standard administrative  information that include details such as the hospital or healthcare facility name, department, director etc.);
(ii) most of the residual identifiers (FNs) are inside the headers ($97\%$);
(iii) FPs are more than FNs outside of headers ($0.44$ FPs per note vs $0.017$ FNs per note), while FNs are common in the headers ($0.59$ FNs per note).

Overall, we found AnonymAI to have a very high recall ($98.0$) with relatively low precision ($65.3$) on entities outside of the headers. These findings are coherent with the design choice described in Section~\ref{sec:methods} about the preference for privacy preservation over the retention of potentially informative clinical text.

\subsection{Hospital-Specific Pipeline}\label{sec:verification_hospital_specific}



AnonymAI does not mask all identifiers,
and the type and frequency of the remaining identifiers differ across hospitals. For this reason, we implemented a second de-identification pipeline adapted to each hospital's notes. As shown in Figure~\ref{fig:deidentification-pipeline}, it has three stages, moving from a manually annotated subset of notes to weakly supervised approaches: 
(1) \textit{header removal}, in which either regular expressions or models trained on a manually annotated sample of notes (\textit{header model}) find and remove administrative headers; 
(2) \textit{named entity recognition}, in which two named entity recognition (NER) models mask the remaining identifiers: a \textit{gold NER model}, trained on the manually annotated notes, and a \textit{silver NER model}, trained on sentences automatically annotated by a Large Language Model (LLM); and 
(3) \textit{post-processing}, in which regular expressions mask the identifiers with a fixed format (e.g., telephone numbers) that are still in clear text.




\begin{table}[ht]
\centering
\label{tab:component_performance}
\small
\setlength{\tabcolsep}{4pt}
\begin{tabular}{lccccccccc|ccc}
\\
\toprule
 & \multicolumn{3}{c}{\textbf{Header model}} & \multicolumn{3}{c}{\textbf{Gold NER model}} & \multicolumn{3}{c}{\textbf{Silver NER model}} & \multicolumn{3}{c}{\textbf{Combined}} \\
\cmidrule(lr){2-4}\cmidrule(lr){5-7}\cmidrule(lr){8-10}\cmidrule(lr){11-13}
\textbf{Hospital} & \textbf{P} & \textbf{R} & \textbf{F1} & \textbf{P} & \textbf{R} & \textbf{F1} & \textbf{P} & \textbf{R} & \textbf{F1} & \textbf{P} & \textbf{R} & \textbf{F1} \\
\midrule
H1 & 98.8 & \textbf{100.0} & 99.4 &99.1 & \textbf{89.8} & 93.3 & 92.5 & \textbf{88.8} & 90.4 & & & \\
H2 & 99.1 & \textbf{99.7} & 99.4 & 94.9 & \textbf{89.1} & 91.9 & 95.4 & \textbf{92.9} & 94.1 & & &\\
H3 & -- & -- & -- & -- & -- & -- & 94.2 & \textbf{88.0} & 90.8 & 65.7 & \textbf{100.0}& 79.3 \\
H4 & -- & -- & -- & -- & -- & -- & 94.7 & \textbf{92.0} & 93.2 &  & &  \\
H5 & -- & -- & -- & -- & -- & -- & 92.3 & \textbf{89.7} & 91.0 & & &  \\
\bottomrule
\end{tabular}
\caption{\textbf{Performance of the components of the hospital-specific pipeline on held-out test data.} 
The \textbf{recall} represents the main metric of interest, as the focus is on privacy preservation (i.e., it is preferable to have a higher number of False Positives than False Negatives). 
The \textit{header model} and the \textit{gold NER model} were trained only for H1 and H2, since in H3, H4 and H5 the annotated samples contained too few headers and identifiers; for these hospitals, the headers were removed with regular expressions that cover \textit{all} the annotated headers.
For \textit{gold} and\textit{ silver NER models} we report the macro-average over identifier categories. The \textit{silver NER model} is tested on a held-out silver annotation sample.
\textit{Gold NER model}'s performance is computed on the residuals of the proprietary software AnonymAI, and \textit{silver NER model}'s on the residuals of the two. 
The \textit{Combined} columns represent the overall performance of the whole de-identification process.
}
\end{table}

\paragraph{(1) Header Removal.}
Many notes start with administrative headers generated by EHR system templates (e.g., the names of the hospital and department, addresses, telephone numbers, and staff names). They contain a large part of the residual identifiers and do not carry any clinical information and can therefore be removed. 
For H1 and H2, the header model was trained from scratch using spaCy\footnote{\url{https://spacy.io/}} (v3.8.16) NER component\footnote{Blank Italian pipeline with the default NER architecture, trained for 30 epochs with dropout 0.2 and batch size increasing from 4 to 32, one note per training example; all the other parameters are the spaCy defaults.} on
a sample of $500$ notes per hospital in which headers had been manually annotated, with half of them kept for testing purposes.
We report precision, recall, and F1 score on these notes in Table~\ref{tab:component_performance}.
In H3, H4 and H5, the annotated samples highlight a very small impact of the headers.
Therefore, for these hospitals, headers were removed using hospital-specific regular expressions that  overall affected only 97, 95, and 26 notes. 

\paragraph{(2) Named Entity Recognition.} 

After the removal of the headers, two hospital-specific NER models recognise the remaining identifiers.
The first one (\textit{gold NER model}) is trained on identifiers manually annotated on the sample of manually annotated notes, while the second (\textit{silver NER model}) is trained with weak supervision using sentences extracted from the notes.

\begin{itemize}[leftmargin=*]
    \item \textit{Gold NER model}: where the density of annotated identifiers in notes allows for it (H1 and H2), a spaCy NER model is trained from scratch on the manual annotations, using the same configuration and training settings as the header model. 
    Its performance on the test sets is reported in Table~\ref{tab:component_performance}. The combination of the proprietary software AnonymAI and the \textit{gold NER model} is estimated to have a recall equal to 99.8 on the test set.




    \item \textit{Silver NER model}: to account for the residual identification risk after the use of \textit{gold NER model}, we (i) automatically label a large set of notes, and (ii) finetune a pretrained Italian spaCy model on this data (\texttt{it\_core\_news\_lg})\footnote{At most 30 epochs, with early stopping on a validation set (15\% of the sentences), dropout 0.2 and batch size increasing from 4 to 32; all the other parameters are the spaCy defaults. The \texttt{MISC} label of the pretrained model is ignored when the model is applied to the notes.}, which already recognizes persons, locations and organizations. 
    The automatic labels are produced in three steps:
 \begin{itemize}
        \item \textit{Candidate sentence mining}: known identifiers are searched for in the corpus with: (i) gazetteers obtained from ISTAT (Italian National Institute of Statistics) of first names\footnote{\url{https://www.istat.it/dati/calcolatori/contanomi/}} and municipalities\footnote{\url{https://www.istat.it/classificazioni-e-definizioni/codici-dei-comuni-delle-province-e-delle-regioni/}}; (ii) organization names extracted from the manually annotated sample; (iii) with regular expressions for telephone numbers, email addresses and dates.
        \item \textit{Blacklist}: gazetteer entries that occur mostly in lowercase in the retrieved sentences (i.e., common words, such as \textit{Colonna}, a surname but usually the spine) are discarded.
        \item \textit{Sampling and LLM annotation}: a sample of 5,000--10,000 sentences per hospital, balanced across values and including negative examples (i.e., sentences with no candidate identifier), is annotated by an LLM with a hospital-specific prompt.
    \end{itemize}

    This step was evaluated on a held-out set of 15\% of the automatically annotated sentences. The combination of the proprietary software AnonymAI, the \textit{gold} amd \textit{silver NER models} is estimated to have a recall equal to 99.98 on the test set.

\end{itemize}    


\paragraph{(3) Post-Processing.} 

The last stage checks the output of the previous ones and harmonises the placeholders. It consists of the following steps:
(i) \textit{check for identifiers in clear text}: regular expressions mask the tax codes, email addresses and telephone numbers that are still in clear text; 
(ii) \textit{Correction of spurious masking}: common words that were partially masked as False Positives (e.g., \textit{via}, i.e., route, mistaken for part of an address) are restored;
(iii) \textit{Merging}: sequences of identical placeholders separated only by white spaces are merged into a single placeholder.
(iv) \textit{Delimitation}: each placeholder is enclosed in square brackets, also when it is attached to other text; 
(v) \textit{Extended rules}: further rules mask names after a title or next to a masked name, staff surnames, identity-card numbers, telephone numbers and dates attached to other text, partial dates and names of local care facilities.

\subsection{Residual Identification Risk}
\label{sec:residual_identifiers}

The de-identification performance evaluations above measure the pipeline performance on a combination of hospital-specific, manually and automatically annotated samples. In this Section, \textbf{we estimate the residual identification risk on the whole corpus of $9.3$ million notes}.
We perform an estimate of how many identifiers remain in clear text by searching all de-identified notes via regular expressions for \textit{tax codes}, \textit{email addresses}, \textit{mobile} and \textit{landline telephone numbers}, \textit{identity-document numbers}, full \textit{dates} (day, month and four-digit year), \textit{month} and \textit{year}, and capitalized words after a title (e.g., \textit{Dott.}, \textit{Sig.ra}). 
For each pattern and hospital, we report all found candidates, and we estimate the residual risk by manually labeling a randomly selected sample of up to $40$ of them as real identifiers or false alarms. The results reported in Table~\ref{tab:residual_identifiers} show that no \textit{tax code}, \textit{email address}, \textit{mobile telephone number} or \textit{identity-document number} was found in clear text. 
The matches of the \textit{landline} patterns are almost all vaccine lot numbers and blood-unit codes. 
The remaining real identifiers are mainly \textit{dates} written in unusual formats 
or as \textit{month} and \textit{year}, and
the \textit{surnames} of clinicians after a title (mostly of repeated mentions), and a few addresses of healthcare institutions.
Notably, the vast majority of these identifiers does not allow for patient identification alone.
Table~\ref{tab:residual_identifiers_total} reports the overall results after hospital aggregation. 
\textbf{Overall, considering the size of the corpus, the residual identifiers are rare: a few hundred of which around half are dates, in 9.3 million notes.}

This analysis allowed us to estimate the residual risk of identification on the whole corpus. Nevertheless, the identifiers found in the context of this analysis have been removed before the final release of the data to guarantee the highest privacy-preservation standards. 

\begin{table}[ht]
\centering
\footnotesize
\label{tab:residual_identifiers}
\begin{tabular}{lrrrrrrrrrr}
\toprule
\textbf{Pattern} & \multicolumn{2}{c}{\textbf{H1}} & \multicolumn{2}{c}{\textbf{H2}}  & \multicolumn{2}{c}{\textbf{H3}}  & \multicolumn{2}{c}{\textbf{H4}}  & \multicolumn{2}{c}{\textbf{H5}} \\
\cmidrule(lr){2-3}\cmidrule(lr){4-5}\cmidrule(lr){6-7}\cmidrule(lr){8-9}\cmidrule(lr){10-11} 
& \textbf{\#} (ann) &exp & \textbf{\#} (ann) &exp & \textbf{\#} (ann) &exp & \textbf{\#} (ann) &exp & \textbf{\#} (ann) &exp  \\
\midrule
Tax code          & 0  (--)    &0 &   0  (--)    &0    &   0 (--)     & 0    & 0   (--)    & 0   & 0   (--)   & 0\\
Email address     & 0  (--)    &0 &   0  (--)    &0    &   0 (--)     & 0    & 0   (--)    & 0   & 0   (--)   & 0\\
Mobile number     & 0  (--)    &0 &   0  (--)    &0    &   0 (--)     & 0    & 0   (--)    & 0   & 0   (--)   & 0\\
Landline number  & 57  (0/40)  &0 &  139 (1/40)  &3.5  & 74  (1/40)   & 1.9  & 62  (2/40)  & 3.1 & 291 (0/40) & 0\\
ID document & 0  (--)    &0 &   0  (--)    &0    & 0   (--)     & 0    & 0   (--)    & 0   & 0   (--)   & 0\\
Title + name &  1.5k  (0/40)  &0 &   11 (0/11)  &0    & 87  (39/40)  & 84.8 & 12  (1/12)  & 1   & 15  (8/15) & 8\\
Street address &  127  (0/20)  &0 &  467 (1/20)  &23.4 & 469 (0/20)   & 0    & 787 (1/20)  & 39.4& 210 (0/20) & 0\\
Full date &         5  (5/5)   &5 &  14  (12/14) &12   & 17  (14/15)  & 15.9 & 6   (6/6)   & 6   & 7   (4/7)   & 4\\
Month and year &    2  (2/2)   &2 &    4   (4/4) & 4   &  78 (15/15)  &   78 & 18  (13/13) & 18  & 2   (2/2)  & 2\\
\bottomrule
\end{tabular}
\caption{\textbf{Candidates selection and manual classification of real identifiers}. For each pattern and hospital: number of candidates in the notes (\textit{\#}); number of actual identifiers / number of manually annotated candidates (\textit{ann}); and the expected number of identifiers still in text after the de-identification pipeline (\textit{exp}).}
\end{table}

\begin{table}[ht]
\centering
\footnotesize
\label{tab:residual_identifiers_total}
\begin{tabular}{lrrc}
\toprule
\textbf{Pattern} & \multicolumn{3}{c}{\textbf{TOT}} \\
\cmidrule(lr){2-4}
 & \textbf{\# candidates} & \textbf{exp cases} & \textbf{exp residuals per note} \\
\midrule
Tax code          & 0    &   0  & 0 \\
Email address     & 0    &  0   & 0 \\
Mobile number     & 0    &  0   & 0 \\
Landline number   & 623  & 8.4  &  $9\times10^{-7}$ \\
ID document &  0   &   0  &  0 \\
Title + name      & 1675 & 93.8 &  $1\times10^{-5}$ \\
Street address    & 2060 & 62.7 &  $7\times10^{-6}$ \\
Full date         & 49   & 42.9 & $5\times10^{-6}$ \\
Month and year    & 104  & 104  &  $1\times10^{-5}$ \\
\bottomrule
\end{tabular}
\caption{\textbf{Overall estimate of residual risk per category}. For each pattern, the number of candidates in the notes (\textit{\#} candidates); the number of expected identifiers still in the notes estimated via the manual classification process of the candidates per hospital (\textit{exp cases}); the expected number of residual identifiers in one note.}
\end{table}

\section{Usage Notes}

We envisage several potential uses of the eCREAM-medCorpus, supporting both methodological advances in medical NLP and improvements in clinical practice. In particular:

\begin{itemize}[leftmargin=*]
    \item \textbf{Improving LLM performance in the medical domain.} The corpus provides a valuable resource for domain-specific post-training of Large Language Models (LLMs), including medical models such as Meditron \citep{chen2023meditron} and MedGemma \citep{sellergren2025medgemma}, with the aim of enhancing their understanding of clinical language, medical terminology, and domain-specific reasoning capabilities, particularly in Italian. This research direction is especially relevant for continual pretraining of small LLMs (e.g., models with around one billion parameters), whose relatively low computational requirements make them suitable for deployment within existing hospital IT infrastructures. Local deployment would enable the processing of clinical information without the need to transfer sensitive patient data to external cloud services, thereby addressing critical privacy and data security concerns.
    \item \textbf{Supporting data-driven improvements in emergency departments (EDs).} As envisaged by the eCREAM project, the corpus enables the systematic extraction of structured clinical information from unstructured notes, supporting large-scale statistical analyses of patient populations, clinical pathways, diagnostic procedures, and treatments. For instance, analysing the relationship between patients' presenting symptoms, and diagnostic procedures, could help identify bottlenecks in clinical pathways and opportunities to reduce waiting times. Similarly, analysing the frequency and diagnostic yield of laboratory tests and imaging procedures for specific clinical conditions could help identify potentially unnecessary investigations and optimise resource allocation without compromising patient safety. Such analyses can inform evidence-based strategies to improve the efficiency and quality of emergency care.
    \item \textbf{Comparing clinical reporting practices across hospitals.} The multi-centre nature of the corpus offers a unique opportunity to investigate similarities and differences in clinical documentation across EDs, including terminology, reporting styles, information completeness, and documentation practices. These analyses may contribute to the harmonisation of clinical reporting and facilitate interoperability across healthcare institutions.
\end{itemize}

\section{Code availability}
The data collection process was composed several steps and involved a number of actors, including information systems providers, hospitals IT, medical doctors, researchers, ethic commitee and more. For this reason, the entire process cannot be made publicly available.


\bibliographystyle{unsrtnat}
\bibliography{references}

\section{Acknowledgements}

This work has been partially funded by the European Union under the Horizon Europe eCREAM Project (Grant Agreement No.101057726). Views and opinions expressed are however those of the authors only and do not necessarily reflect those of the European Union or the European Health and Digital Executive Agency (HADEA). Neither the European Union nor the granting authority can be held responsible for them.













\clearpage

\end{document}